\RequirePackage[T1]{fontenc}
\documentclass[letterpaper, 10 pt, conference]{ieeeconf}
\IEEEoverridecommandlockouts
\usepackage{cite}
\usepackage{amsmath,amssymb}
\usepackage{dsfont}
\usepackage{graphicx}
\usepackage{booktabs}
\usepackage{siunitx}
\usepackage{xcolor}
\usepackage[colorlinks=true,allcolors=blue]{hyperref}
\usepackage{url}
\hypersetup{
  pdftitle={Sizing Humanoid Actuators from Constraint Activity in Torque-Conditioned Whole-Body Policies},
  pdfauthor={Filippo Luca Ferretti, Fabio Bergonti, Melissa Taliani, Lorenzo Moretti, Davide Gorbani, Ines Sorrentino, Giulio Romualdi}}

\DeclareSIUnit\Nm{\newton\metre}

\newcommand{\dbEntries}{213}

\newcommand{\dbVendors}{14}

\newcommand{\fitAlpha}{0.58}
\newcommand{\fitAlphaSE}{0.02}
\newcommand{\fitK}{0.092}
\newcommand{\fitRSq}{0.76}
\newcommand{\fitN}{197}
\newcommand{\fitRMS}{35}

\newcommand{\nGroups}{11}
\newcommand{\nActuators}{22}
\newcommand{\satBudget}{0.5}
\newcommand{\satEta}{0.99}
\newcommand{\satScale}{3}
\newcommand{\satFloorHi}{0.01}
\newcommand{\satFloorLo}{0.0026}

\newcommand{\nUnder}{2}
\newcommand{\nOver}{8}
\newcommand{\underGroup}{ankle}
\newcommand{\underGroupB}{knee}
\newcommand{\underGroups}{ankle and knee}
\newcommand{\ankleBuilt}{60}
\newcommand{\ankleReq}{90}
\newcommand{\ankleSatBuilt}{2.3}
\newcommand{\ankleSatReq}{0.3}

\newcommand{\kneeSatBuilt}{0.7}
\newcommand{\massBuilt}{30.7}
\newcommand{\massRec}{26.7}

\newcommand{\nSKUrec}{5}
\newcommand{\tRewardMax}{1.05}
\newcommand{\nDraws}{32}
\newcommand{\sdReward}{0.079}
\newcommand{\sigBuilt}{2.14}
\newcommand{\sigCo}{0.61}
\newcommand{\sigRatio}{3.5}
\newcommand{\tostP}{0.001}
\newcommand{\tostRel}{<}
\newcommand{\tostMargin}{0.16}
\newcommand{\tostBound}{0.060}
\newcommand{\ctrlTmax}{4.16}

\newcommand{\ctrlWideT}{0.12}
\newcommand{\ctrlWideP}{0.90}
\newcommand{\massEvalLo}{25.2}
\newcommand{\massEvalHi}{30.7}
\newcommand{\massEvalBoM}{25.9}

\newcommand{\deepDraws}{32}
\newcommand{\deepThin}{8}
\newcommand{\deepGroups}{11}

\newcommand{\budgetStrict}{0.25}
\newcommand{\budgetAnkleLoB}{150}

\newcommand{\budgetAnkleHiB}{90}

\newcommand{\goReach}{25}            

\newcommand{\goBuiltHip}{23.7}
\newcommand{\goStrongHip}{43.8}
\newcommand{\goStrongUnreach}{13.5}  
\newcommand{\goSeeds}{3}
\newcommand{\goGain}{15.3}           
\newcommand{\goT}{4.64}

\newcommand{\goFrozenLo}{0.014}      
\newcommand{\goFrozenHi}{-0.050}

\newcommand{\abDraws}{16}
\newcommand{\abLevels}{5}
\newcommand{\abLo}{60}
\newcommand{\abMid}{120}

\newcommand{\abFrozenRho}{+0.044}
\newcommand{\abFrozenRhoP}{0.698}
\newcommand{\abFrozenT}{0.03}
\newcommand{\abFrozenTP}{0.976}

\newcommand{\abScaleT}{4.32}
\newcommand{\abScaleTP}{<0.001}
\newcommand{\abScaleGain}{7.0}

\newcommand{\abScaleFlatTP}{0.148}
\newcommand{\abScaleFlatDelta}{-5.9}
\newcommand{\abMeans}{0.99, 1.01, 1.06, 1.03, 1.00}

\newcommand{\abSatFrozReq}{0.27}
\newcommand{\abSatCondReq}{0.62}

\newcommand{\composeWorst}{torso roll}

\newcommand{\composeWorstComp}{0.42}

\newcommand{\composeAnkleBuilt}{1.92}
\newcommand{\composeAnkleComp}{0.38}
\newcommand{\catBuilt}{17.2}
\newcommand{\catRec}{15.8}
\newcommand{\basePeakMass}{30.7}
\newcommand{\basePeakAnkle}{60}
\newcommand{\basePeakFifMass}{38.0}
\newcommand{\basePeakFifAnkle}{90}
\newcommand{\baseRmsMass}{33.6}
\newcommand{\baseRmsAnkle}{150}
\newcommand{\baseRho}{0.25}
\newcommand{\skuAssign}{\SI{250}{\Nm} at the hip pitch and knee, \SI{120}{\Nm} at the hip roll, \SI{90}{\Nm} elsewhere}
\newcommand{\skuN}{3}
\newcommand{\skuSet}{90;120;250}

\newcommand{\skuCatBuilt}{17.2}
\newcommand{\skuCatDelta}{2.4}
\newcommand{\skuWorst}{0.44}
\newcommand{\skuWorstGroup}{ankle}
\newcommand{\skuWorstLo}{0.36}
\newcommand{\skuWorstHi}{0.51}
\newcommand{\skuWorstDrawLo}{0.12}
\newcommand{\skuWorstDrawHi}{1.07}
\newcommand{\skuBuiltWorst}{1.92}

\newcommand{\skuTaskWorst}{1.24}
\newcommand{\skuTaskWorstGroup}{ankle}
\newcommand{\skuTaskWorstTask}{locomotion}

\newcommand{\rfReqOracle}{90}
\newcommand{\rfReqSpec}{90}

\newcommand{\rfCorr}{0.991}

\newcommand{\rfOracleReq}{0.29}
\newcommand{\rfSpecReq}{0.45}

\newcommand{\rfKneeCorr}{0.995}

\newcommand{\rfKneeHi}{250}

\newcommand{\rfKneeOracleHi}{0.89}
\newcommand{\rfKneeSpecHi}{0.65}

\newcommand{\rfShldReqOracle}{40}
\newcommand{\rfShldReqSpec}{40}
\newcommand{\rfShldCorr}{0.997}

\newcommand{\rfShldOracleLo}{0.20}
\newcommand{\rfShldSpecLo}{0.075}

\newcommand{\rfGroups}{3}

\newcommand{\hhSeeds}{3}
\newcommand{\hhTasks}{3}
\newcommand{\hhPlateau}{20}
\newcommand{\hhN}{9}
\newcommand{\hhWins}{9}

\newcommand{\hhSignP}{0.004}
\newcommand{\hhLoco}{3.5}
\newcommand{\hhLocoSd}{0.5}
\newcommand{\hhKneel}{1.5}
\newcommand{\hhKneelSd}{0.3}
\newcommand{\hhLat}{0.6}
\newcommand{\hhLatSd}{0.1}
\newcommand{\hhEpN}{9}
\newcommand{\hhEpWins}{8}

\newcommand{\hhEpSignP}{0.039}

\newcommand{\seBuilt}{0.111}

\newcommand{\seReq}{0.026}

\newcommand{\mcSteps}{300}
\newcommand{\mcTotal}{11}

\newcommand{\mcLower}{6}
\newcommand{\mcHigher}{0}

\newcommand{\mcAnkleC}{90}

\newcommand{\mcErrC}{7.0}
\newcommand{\mcErrU}{6.7}

\newcommand{\comPeakX}{1.38}

\newcommand{\comWorstPeak}{108}

\newcommand{\comSkuArm}{90}

\newcommand{\platform}{our humanoid platform}
\newcommand{\quadruped}{a commercial quadruped}

\begin{document}

\title{\LARGE\bfseries
Sizing Humanoid Actuators from Constraint Activity \\in Torque-Conditioned Whole-Body Policies
}

\author{Filippo Luca Ferretti$^{1,2}$, Fabio Bergonti$^1$, Melissa Taliani$^1$, Lorenzo Moretti$^1$,\\
  Davide Gorbani$^{1,2}$, Ines Sorrentino$^1$ and Giulio Romualdi$^1$%
  \thanks{$^1$\,Generative Bionics, Genoa, Italy.}%
  \thanks{$^2$\,Department of Computer Science, The University of Manchester, Manchester, UK.}%
  \thanks{\textit{Preprint.} This work has been submitted to the IEEE for possible publication.
  Copyright may be transferred without notice, after which this version may no longer be accessible.}}

\maketitle
\thispagestyle{empty}
\pagestyle{empty}

\begin{abstract}
Actuator requirements depend on motions produced by controllers that are often developed
after hardware selection. We present a simulation-based sizing workflow using whole-body
motion-tracking policies conditioned on per-joint peak-torque ratings. With network weights
fixed during evaluation, we measure \emph{constraint activity}: the fraction of control steps
at or near an actuator's torque limit. On a \nActuators-actuator humanoid performing six
loaded tasks, similar nominal returns coexist with differences of up to \sigRatio-fold
in ankle constraint activity among the evaluated designs. Marginal sweeps convert this
statistic into group-level torque requirements, accompanied by measured speed and power
demands. We evaluate the assembled ratings against a chosen pooled activity budget and
consolidate them into a \skuN-rating specification, preserving the as-built number of
rating classes. Per-design specialists reproduce the ankle and shoulder-roll selections
and agree that the knee remains unresolved under its task-specific budget. Fine-tuning
comparisons provide additional control-performance evidence, while separate humanoid and
quadruped experiments show that action parameterization also affects demand and performance.
The requirements remain conditional on the evaluated policies, task mixture, and activity
budget.
\end{abstract}

\section{Introduction}

Humanoid actuators are often selected before their controller is developed. Requirements
are commonly estimated from a few demanding postures, and the controller is then trained
to operate within the selected limits. These estimates cannot anticipate how a learned
whole-body controller will distribute load. Conservative choices may oversize some groups
while still leaving others short of torque.

Learned co-design treats hardware as a decision variable, evaluates each candidate with a
controller, and searches among the designs~\cite{ha2018cooptimization,schaff2019jointly,chen2020hardware}.
Many learning-based methods use policy return as the evaluation metric. Other methods
optimize engineering objectives directly~\cite{ha2018cooptimization,bravo2020versatile}, and
meta-reinforcement learning adapts a policy to each candidate before evaluating
it~\cite{belmonte2022meta}. We consider per-joint peak torque and ask which actuator
requirements can be inferred from these evaluations.

We train one motion-tracking policy per task with peak-torque ratings resampled at each
training reset. During evaluation, we freeze the network weights and impose a candidate
design. The effort limits clip torque as intended, but return does not distinguish three
designs spanning \SIrange{\massEvalLo}{\massEvalHi}{\kilogram} of actuator mass over
\nDraws{} evaluations. These runs already condition the action scale on the rating.
A fixed-scale control leaves the widest mass-gap comparison unresolved, although another
pair separates (Sec.~\ref{sec:reward}).

Return and constraint activity answer different questions. Return scores nominal task
performance; constraint activity measures how often achieving that performance nearly
exhausts an actuator's torque limit. The latter provides complementary sizing evidence from
the same rollouts. An inactive clip cannot change applied torque when the command is held
fixed (Sec.~\ref{sec:why}), but a sweep can reveal where the limit begins to bind. Activity
separates the three designs by up to \sigRatio-fold. Sweeping one group at a time, with the
others held at their as-built ratings, produces a requirement curve for each group.

We make three contributions. First, we show that similar returns can be obtained with different
torque-limit activity in the evaluated designs (Sec.~\ref{sec:reward}). Second, we use
marginal sweeps and composed-design evaluation to derive group requirements, with checks
against specialists on \rfGroups{} groups, design-dependent mass, and the as-built
platform (Secs.~\ref{sec:rf},~\ref{sec:h2h}). Third, we identify roll as the more constrained
axis of a parallel ankle and produce a \skuN-rating specification for the
\nActuators-actuator humanoid. The specification is evaluated as a set; the mechanism
analysis identifies a cause that a search over peak-torque ratings alone does not name.

\section{Related Work}
\label{sec:related}

Morphology and control have been jointly optimized using trajectory
optimization~\cite{ha2018cooptimization}, reinforcement learning over design
parameters~\cite{ha2019agentdesign}, differentiable hardware
relaxations~\cite{chen2020hardware}, evolution over body graphs~\cite{gupta2021embodied},
and stochastic programming~\cite{bravo2020versatile}. These methods differ in both their
design representation and objective. Two learning-based approaches are particularly close
to ours. Bjelonic et al.~\cite{bjelonic2023pea} use a design-conditioned policy and Bayesian
optimization, reporting agreement between return and torque-square efficiency.
EA-CoRL~\cite{jin2025eacorl} uses return as fitness and adapts the controller to each
candidate. We do not propose a better optimizer. We examine what a frozen conditioned
policy can resolve without per-design retraining, and what constraint activity adds to its
return-based evaluation.

Actuator-selection methods start from a demand profile. Analytical approaches select
motors and transmissions for a specified duty profile~\cite{roos2006optimal}, while legged
robot studies derive requirements from assumed gaits and impact
models~\cite{wensing2017proprioceptive}. Parallel-ankle design methods optimize geometry
against reference trajectories whose torques come from simulation or
experiments~\cite{cervettini2025ankle}. We instead measure the demand profile from a learned
whole-body controller across a task suite. This includes demands beyond the gait-based
profiles above and identifies the task responsible for each requirement.

Our controllers are motion-tracking policies~\cite{peng2018deepmimic,radosavovic2024humanoid,beyondmimic},
trained with proximal policy optimization (PPO)~\cite{schulman2017ppo} in a parallel
simulator~\cite{mittal2023orbit,rudin2022minutes}. Conditioning on randomized dynamics is
established practice for sim-to-real transfer~\cite{kumar2021rma,lee2020learning}.
Here, the conditioning variable is a hardware rating selected by the engineer rather than
an unknown environment parameter.

Action parameterization affects learned locomotion~\cite{pengvdp2017actionspace}, and
position targets with fixed gains are widely used~\cite{rudin2022minutes,lee2020learning}.
Section~\ref{sec:reach} separately measures the effect of tying action scale to actuator
rating. We also draw on work on the reliability of return comparisons~\cite{henderson2018matters},
applying that scrutiny to hardware rather than learning algorithms.

\section{Method}
\label{sec:method}

\begin{figure}[t]
\centering
\includegraphics[width=\columnwidth]{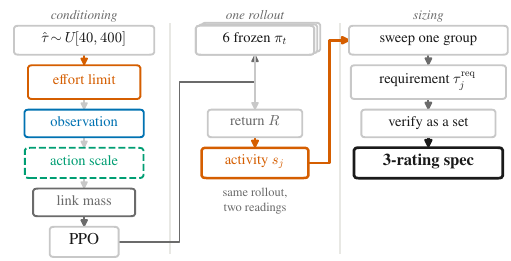}
\caption{Design evaluation and actuator sizing. Ratings are resampled during training and
held at the candidate values during evaluation. The main evaluations condition both the
policy and action scale on the rating and couple actuator mass to dynamics.
Section~\ref{sec:reach} varies the dashed action-scale channel separately.
Return is gray; constraint activity is orange.}
\label{fig:system}
\end{figure}

\begin{table}[t]
\centering
\caption{Notation.}
\label{tab:notation}
\scriptsize
\begin{tabular}{@{}l@{\hspace{5pt}}p{0.70\columnwidth}@{}}
\toprule
Symbol & Meaning \\
\midrule
$N,\;J$ & actuated joints ($\nActuators$) and actuator groups ($\nGroups$) \\
$\mathcal{U}_j,\;n_j$ & joints of group $j$, and their number $n_j=|\mathcal{U}_j|$ \\
$\hat\tau_j$ & peak-torque rating of group $j$ (\si{\Nm}); $\hat\tau_{(i)}$ per joint \\
$\hat{\boldsymbol{\tau}}$ & the rating vector $(\hat\tau_1,\dots,\hat\tau_J)$, i.e.\ a design \\
$u_i(t)$ & commanded torque, before saturation (\si{\Nm}) \\
$s_j$ & fraction of near-limit samples \eqref{eq:sat}, over units and time \\
$s^\star$ & budget separating adequate from short (\satBudget\,\%) \\
$T,\, K,\, D$ & control steps, tasks, and draws per point \\
$K_p,\,K_d$ & joint-controller gains (\si{\Nm\per\radian}, \si{\Nm\second\per\radian}) \\
$\boldsymbol\alpha,\,\kappa$ & action scale (\si{\radian}) and its dimensionless coefficient \\
$r,\,\rho$ & Pearson and Spearman correlation \\
$|t|,\,p$ & test statistic and $p$-value; each test is named where it is used
($t$ alone is time) \\
\bottomrule
\end{tabular}
\end{table}

The workflow trains a design-conditioned policy, measures its torque-limit activity, and
sweeps each group to select a rating. The assembled ratings are then evaluated together.

\subsection{Design-Conditioned Policies}
\label{sec:cond}
Figure~\ref{fig:system} shows the evaluation loop. Let $\boldsymbol q\in\mathbb{R}^{N}$ be
the actuated configuration and $\boldsymbol\tau\in\mathbb{R}^{N}$ the applied torque,
with $N=\nActuators$. We partition the actuators into $J=\nGroups$ groups
$\{\mathcal{U}_j\}_{j=1}^{J}$. Group $j$ contains $n_j=|\mathcal{U}_j|$ units that share a
part number and rating $\hat\tau_j$. Left and right limbs use identical hardware, and the
two motors of each ankle are mechanically coupled. A design is
$\hat{\boldsymbol\tau}\in\mathbb{R}^{J}$, with per-joint limits
$\hat\tau_{(i)}=\hat\tau_j$ for $i\in\mathcal{U}_j$.

At each training reset, we draw each $\hat\tau_j$ independently and uniformly from
$[40,400]~\si{\Nm}$, impose the effort limits, and append the ratings to the observation.
During evaluation, the network weights are fixed, and the candidate ratings are imposed.
We call this policy a \emph{design oracle}: it estimates demand without per-design
retraining. To verify limit enforcement, we drive every joint into saturation at
\SI{40}{\Nm} for 20 steps; the maximum applied effort is exactly \SI{40.0}{\Nm}.

\subsection{Rollout Measurements}
\label{sec:readout}
A rollout of $T$ control steps records $\tau_i(t)$ and $\dot q_i(t)$ for every joint.
We summarize each hardware group over its $n_j$ units and over time:
\begin{align}
s_j &= \frac{1}{n_j T}\sum_{i\in\mathcal{U}_j}\sum_{t=1}^{T}
       \mathds{1}\!\left[\,|\tau_i(t)| \ge \eta\,\hat\tau_j\right]
   &&\text{constraint activity}\label{eq:sat}\\
\tau_{c,j} &= \Big(\frac{1}{n_j T}\sum_{i\in\mathcal{U}_j}\sum_{t=1}^{T}\tau_i(t)^2\Big)^{1/2}
   &&\text{continuous load}\label{eq:rms}\\
\omega_j^{q} &= Q_q\big(\{|\dot q_i(t)|\}_{i\in\mathcal{U}_j,\,t\le T}\big)
   &&\text{duty-rated speed}\label{eq:vel}
\end{align}
Here $\eta=\satEta$ and $Q_q$ is the $q$-quantile. Equation~\eqref{eq:sat} measures
near-limit occupancy; $\tau_{c,j}$ is root-mean-square (RMS) torque. Figure~\ref{fig:signal}a
illustrates the counted event. Across $K=6$ tasks and $D=32$ draws, we average activity and
report the demand columns as 95th percentiles. The sampling resolution is one step of one
unit, $(n_j K D T)^{-1}$, or \satFloorLo{} to \satFloorHi{} in Table~\ref{tab:spec}'s units.
Entries with no observed near-limit event are marked at that resolution, not as a confidence
bound.

Each draw is a fixed-horizon evaluation block initialized with its own motion clip, phase,
payload, and pose noise. We discard the \num{20} steps following each reset and count the
later steps, including those from restarted episodes. These statistics therefore measure
sampled demand, not task success. Activity drives the rating selection. RMS torque and
speed provide additional supplier requirements; we report the continuous-torque check
$\mathrm{RMS}_j\le c\,\hat\tau_j$, with $c=\baseRho$, rather than enforcing it in
our activity-based selection.

\subsection{Interpreting Constraint Activity}
\label{sec:why}
Two rating-dependent channels matter for interpreting activity. Let $u_i(t)$ be the
commanded torque before saturation. The \emph{effort-limit channel} clips that command:
\begin{equation}
\tau_i(t)=\operatorname{clip}\big(u_i(t),\,-\hat\tau_{(i)},\,\hat\tau_{(i)}\big),
\qquad i\in\mathcal{U}_j,
\label{eq:clip}
\end{equation}
The \emph{informational channel} supplies $\hat{\boldsymbol\tau}$ to the policy, allowing $u_i$ to depend on the full rating vector. Equation~\eqref{eq:clip} limits the applied
torque; action scaling and mass coupling introduce additional dependencies discussed below.

Consider first what \eqref{eq:sat} measures. Clipping alters the torque when $|u_i(t)|>\hat\tau_{(i)}$, while \eqref{eq:sat} counts the slightly wider event $|u_i(t)|\ge\eta\,\hat\tau_j$. That makes $s_j$ a deliberately conservative survival probability,
\begin{equation}
s_j(\hat{\boldsymbol\tau})\;=\;1-\hat F_j\!\big(\eta^-\hat\tau_j\,;\hat{\boldsymbol\tau}\big),
\label{eq:surv}
\end{equation}
where $\hat F_j(\cdot\,;\hat{\boldsymbol\tau})$ is the empirical cumulative distribution of $|u_i|$ over the group
and the rollout, evaluated from below so that the closed event of \eqref{eq:sat} is counted. The tolerance $\eta<1$ avoids the floating-point equality that exact clipping would require. Since consecutive steps are autocorrelated, dispersion is taken across the $D$ draws rather than across $T$: the standard error is \SI{\seBuilt}{\percent} at the as-built \underGroup{} rating and \SI{\seReq}{\percent} at its requirement, against signals of \SI{\ankleSatBuilt}{\percent} and \SI{\ankleSatReq}{\percent}. Because the demand law is itself indexed by $\hat{\boldsymbol\tau}$, $s_j$ is monotone in $\hat\tau_j$ only empirically, which the criterion below must tolerate.

The clip alone cannot reveal unused capacity through return. Let
$\mathcal{A}(\hat{\boldsymbol\tau})=\{(i,t):|u_i(t)|>\hat\tau_{(i)}\}$ be the active set.
If $\mathcal{A}=\emptyset$, clipping leaves the command unchanged. With the commanded
torques, inertial parameters and action scale fixed, this inactive pathway has no local
effect on the trajectory or return:
\begin{equation}
\partial R/\partial\hat\tau_j\big|_{u,\,\boldsymbol m,\,\boldsymbol\alpha\ \mathrm{fixed}}=0
\quad\text{wherever}\quad s_j(\hat{\boldsymbol\tau})=0 .
\label{eq:blind}
\end{equation}
Equation~\eqref{eq:blind} describes the direct clipping pathway, not the full dependence of
a conditioned policy's return on design. Commands, action scaling, and mass can still change
with the rating. When the clip binds, its effect on return depends on the reward and
trajectory. Activity instead counts near-limit events directly. Sections~\ref{sec:results}
and~\ref{sec:reach} compare these quantities empirically.

\subsection{Selecting Group Ratings}
\label{sec:criterion}
We estimate marginal requirements by varying one actuator group while holding the others
at their as-built ratings. For group $j$, we use
$\mathcal{G}=\{40,60,90,120,150,200,250\}~\si{\Nm}$ and define
$s^{\mathrm{m}}_j(\tau)=s_j\big(\tau\mathbf{e}_j+\hat{\boldsymbol\tau}^{\mathrm{b}}\odot(\mathbf{1}-\mathbf{e}_j)\big)$,
where $\mathbf{e}_j$ is the $j$th basis vector, $\odot$ denotes elementwise multiplication,
and $\hat{\boldsymbol\tau}^{\mathrm{b}}$ contains the as-built ratings. A uniform sweep does
not isolate this marginal demand: the \underGroup{} has \SI{\ankleSatReq}{\percent}
activity when swept alone to \SI{\ankleReq}{\Nm}, yet still clips when all groups are set
to \SI{200}{\Nm}. Given an activity budget $s^\star$, we select
\begin{equation}
\tau^{\mathrm{req}}_j=\min\big\{\tau\in\mathcal{G}\;:\;
  s^{\mathrm{m}}_j(\tau')\le s^\star\;\;\forall\,\tau'\in\mathcal{G},\,\tau'\ge\tau\big\},
\label{eq:req}
\end{equation}
the smallest rating that meets the budget at that and every larger tested value. The suffix
condition avoids accepting a temporary dip in a nonmonotonic curve. If no grid point
qualifies, the group is unresolved.

We use an activity budget $s^\star$ of \SI{0.5}{\percent} as an engineering choice balancing torque utilization against actuator size. The sensitivity analysis below shows how the selected ratings change with this budget; other task mixtures may require a different criterion.

The marginal ratings need not remain adequate together because each group's demand depends
on the full design. We therefore evaluate the assembled vector and apply
$\boldsymbol\tau^{k+1}=\mathrm{raise}\big(\boldsymbol\tau^{k},\{j:s_j(\boldsymbol\tau^{k})>s^\star\}\big)$.
The operation raises each violating group by one grid point. We stop when all groups meet
the budget or report failure when a violating group reaches the grid ceiling. This
finite, raise-only repair terminates, but it need not find a feasible design and cannot
trade an increase in one group for a decrease elsewhere.

\subsection{Actuator Mass Modeling}
\label{sec:mass}
\begin{figure}[t]
\centering
\includegraphics[width=\columnwidth]{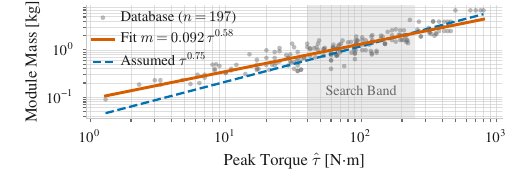}
\caption{Module mass against peak torque for the \fitN{} catalog modules publishing both.
Shaded: the band every candidate occupies. Dashed: the $\tau^{0.75}$ scaling usually assumed.}
\label{fig:mass}
\end{figure}

We estimate actuator mass from a catalog of \dbEntries{} commercial quasi-direct-drive
modules from \dbVendors{} vendors~\cite{gbactuatordb}. Of these, \fitN{} publish both
mass and peak torque. Ordinary least squares on $\log m$ against $\log\tau$ gives
\begin{equation}
m/\si{\kilogram}=\fitK\,(\tau/\si{\Nm})^{\fitAlpha},\qquad
\alpha=\fitAlpha\pm\fitAlphaSE,
\label{eq:mass}
\end{equation}
with $R^2=\fitRSq$ and a \SI{\fitRMS}{\percent} RMS relative residual, also obtained
under leave-one-out cross-validation.

Equation~\eqref{eq:mass} serves two purposes: pricing candidate designs and assigning
actuator masses for link-inertia updates. Its numerical error therefore affects simulated
dynamics and estimated mass. We separately price each design using the lightest
catalog part that covers each rating. Agreement in the direction of a mass change supports
the pricing comparison; it does not validate the simulated inertias.

The fitted exponent \fitAlpha{} is below the commonly assumed $0.75$. Since torque density
scales as $\hat\tau^{1-\alpha}$, the fit predicts faster density improvement with size.
Within the \SIrange{40}{250}{\Nm} candidate band, however, the relationship is much weaker
(Fig.~\ref{fig:mass}). We therefore report no mass comparison from the fit alone.

\section{Experimental Setup}
\label{sec:setup}
The platform is \platform, a quasi-direct-drive humanoid with \nActuators{} actuated joints:
three hip degrees of freedom, a knee and two coupled ankle motors per leg; three shoulder
degrees of freedom and an elbow per arm; and torso roll and yaw. Its actuators use three
commercial stock-keeping units (SKUs) rated \SIlist{200;120;60}{\Nm}.

\begin{figure*}[t]
\centering
\includegraphics[width=\textwidth]{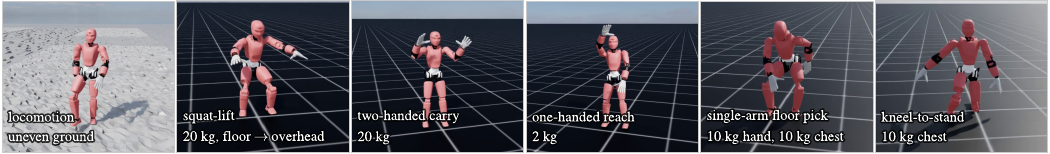}
\caption{The six loaded behaviors used for sizing. Each frame follows a predefined
selection rule rather than visual preference. Payloads are added link masses and are
not rendered.}
\label{fig:tasks}
\end{figure*}

Each behavior in Fig.~\ref{fig:tasks} has its own motion prior, payload, and conditioned
policy, trained for \num{30000}--\num{50000} iterations in
Isaac Lab~\cite{mittal2023orbit}. Locomotion runs over \SIrange{5}{10}{\centi\metre}
boxes without terrain observations, so the policy responds to disturbances rather than
planning footholds.

The tracking reward is
$R=\sum_k w_k\exp(-e_k^2/\sigma_k^2)-\lambda_a\lVert\boldsymbol a_t-\boldsymbol a_{t-1}\rVert^2-\lambda_q c_q$.
The six errors $e_k$ cover global anchor pose and per-body relative pose and velocity.
Weights and widths are fixed, with action-rate and joint-limit penalties
$\lambda_a=0.1$ and $\lambda_q=10$. No term explicitly contains torque, current or actuator
mass. Nevertheless, a rating-dependent action scale changes the reward's interpretation:
the same physical target requires a smaller normalized action at larger $\alpha_i$, reducing
its action-rate penalty in proportion to $\alpha_i^{-2}$. The humanoid comparison in
Sec.~\ref{sec:reach} therefore changes both action authority and regularization.
The quadruped comparison measures speed directly, rather than using this return statistic.

We normalize each task's return by its as-built mean. Actor and critic networks have
$[1024,512,256,128]$ hidden units with exponential linear unit (ELU) activations.
Rollouts last $T=500$ steps, training uses \num{4096} parallel environments, and one sweep
point takes about \SI{8}{\minute}. Section~\ref{sec:reach} also evaluates \quadruped,
a \num{12}-actuator platform in MuJoCo~\cite{todorov2012mujoco}, where per-design
retraining is less costly.

\section{Results}
\label{sec:results}

\begin{figure*}[t]
\centering
\includegraphics[width=\textwidth]{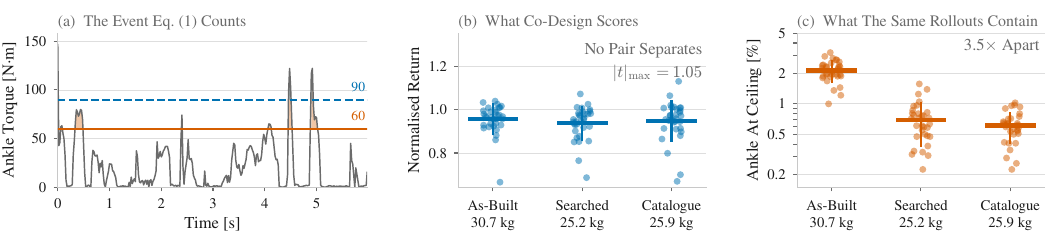}
\caption{(a) Illustrative torque trace from a separate high-limit rollout, selected for
visible near-limit events. Lines show nominal ratings rather than $\eta\hat\tau$.
(b,c) The same candidate evaluations scored by return and activity.
Bars show mean $\pm$ one standard deviation.}
\label{fig:signal}
\end{figure*}

\subsection{Comparing Designs by Return}
\label{sec:reward}
We compare three candidate designs: the as-built set (\SI{\massEvalHi}{\kilogram}),
a continuous rating vector from a bi-objective NSGA-II search~\cite{deb2002nsga2},
and its clustered rating vector (\SI{\massEvalBoM}{\kilogram}). These are the
return-search candidates in Fig.~\ref{fig:signal}, not the activity-based specification
derived below. We evaluate each \nDraws{} times, alternating across environment slots
to avoid assigning systematically easier terrain to one design.

No pair has a statistically resolved return difference (Fig.~\ref{fig:signal}b);
the largest Welch statistic is $|t|=\tRewardMax$. The average within-design standard
deviation is \sdReward, so a $\pm\sdReward$ interval is about as wide as the
search's Pareto-front span (\numrange{0.95}{1.11}).

Failure to detect a difference is not evidence of equivalence. We therefore use two
one-sided tests with an equivalence margin of \tostMargin{} normalized return, the same
Pareto-front span. Every pair meets that tolerance ($p\tostRel\tostP$).
No absolute pairwise difference plus its \SI{95}{\percent} confidence half-width exceeds
\tostBound. Wider margins would give the same equivalence conclusion, but smaller
performance differences are not excluded.

Two follow-up evaluations test the sensitivity of this result. Increasing the sample to
\num{60} draws does not stabilize the ranking; the as-built design remains nominally best.
The main evaluations already use conditioned action scaling. With the scale fixed instead,
the clustered return-search candidate separates from the as-built design
($|t|=\ctrlTmax$), but the widest mass-gap pair,
\SIrange{\massEvalLo}{\massEvalHi}{\kilogram}, does not
($|t|=\ctrlWideT$, $p=\ctrlWideP$). This control evaluates policies under a mapping
different from their training configuration.

The main comparison illustrates the distinction between nominal performance and torque
utilization. Similar returns coexist with different amounts of near-limit activity.
Equation~\eqref{eq:blind} explains why unused capacity has no effect through the clipping
path alone; it does not establish the full cause of the observed return
distribution~\cite{henderson2018matters}.

\subsection{Comparing Designs by Constraint Activity}
\label{sec:sat}
\begin{figure*}[t]
\centering
\includegraphics[width=\textwidth]{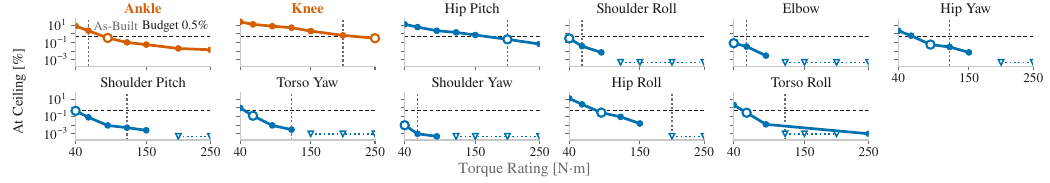}
\caption{Constraint activity \eqref{eq:sat} against torque rating, one panel per actuator group, swept alone with every other group held at its as-built rating.}
\label{fig:sat}
\vspace{1.5pt}
{\scriptsize\raggedright\setlength{\parindent}{0pt}
Dashed: the as-built rating. Marker: the requirement at the \SI{\satBudget}{\percent} budget
(dotted). Open triangles: no step at the ceiling was observed, drawn at the sampling
resolution. Orange: the \nUnder{} groups still on the falling part of their own curve.\par}
\end{figure*}

The same rollouts distinguish the designs by up to \sigRatio-fold in activity
(Fig.~\ref{fig:signal}c). The as-built \underGroup{} is near its limit for
\SI{\sigBuilt}{\percent} of control steps, compared with as little as
\SI{\sigCo}{\percent} for the return-search candidates. Its marginal six-task sweep
gives \SI{\ankleSatBuilt}{\percent} at the as-built rating.
Figure~\ref{fig:sat} shows the group curves used for selection. A low-activity region
suggests that a rating may be reduced; Eq.~\eqref{eq:req} determines how far the
tested curve supports that reduction.

\subsection{Assembling and Consolidating the Design}
\begin{table}[t]
\centering
\caption{Measured actuator requirement at the \SI{\satBudget}{\percent} constraint-activity budget.}
\label{tab:spec}
\footnotesize
\setlength{\tabcolsep}{2.2pt}
\begin{tabular}{@{}lcccccccc@{}}
\toprule
Group & $n_j$ & built & req. & $s_j^{\mathrm b}$ & $\tau_c$ & $\omega_{\text{rms}}$ & $\omega_{99}$ & $P_{99}$\\
 & & \si{\Nm} & \si{\Nm} & $10^{-\satScale}$ & \si{\Nm} & \si{\radian\per\second} & \si{\radian\per\second} & \si{\watt}\\
\midrule
knee & 2 & 200 & 250 & 6.59 & 76 & 2.5 & 9.2 & 825 \\
hip pitch & 2 & 200 & 200 & 2.3 & 70 & 1.7 & 6.7 & 675 \\
hip roll & 2 & 200 & 90 & $<$0.0052 & 39 & 0.8 & 2.8 & 125 \\
hip yaw & 2 & 120 & 90 & 0.307 & 27 & 1.2 & 4.2 & 125 \\
ankle & 4 & 60 & 90 & 22.6 & 35 & 2.8 & 9.2 & 708 \\
torso yaw & 1 & 120 & 60 & 0.0313 & 16 & 0.8 & 2.8 & 75 \\
torso roll & 1 & 120 & 60 & $<$0.01 & 22 & 0.8 & 3.0 & 125 \\
shoulder pitch & 2 & 120 & 40 & 0.0521 & 13 & 1.2 & 5.2 & 125 \\
shoulder roll & 2 & 60 & 40 & 0.375 & 13 & 1.0 & 3.8 & 75 \\
shoulder yaw & 2 & 60 & 40 & 0.0104 & 5 & 0.9 & 4.2 & 25 \\
elbow & 2 & 60 & 40 & 0.344 & 7 & 1.0 & 3.8 & 25 \\
\bottomrule

\end{tabular}
\vspace{1.5pt}
{\scriptsize\raggedright\setlength{\parindent}{0pt}
Symbols are defined in Table~\ref{tab:notation}. $\tau_c$ is RMS torque \eqref{eq:rms},
$\omega_{99}$ the 99th percentile of $|\dot q|$ \eqref{eq:vel}, $P_{99}$ that of
$|\tau\dot q|$. $s_j^{\mathrm b}$ is activity at the as-built rating; demand columns use the required
design, as 95th percentiles over tasks and draws. Entries marked $<$ sit at the sampling
floor of Sec.~\ref{sec:readout}.\par}
\end{table}

Table~\ref{tab:spec} gives the marginal requirements. Of \nGroups{} groups,
\nUnder{} are undersized---the \underGroups---and \nOver{} permit reductions.
The \underGroup{} is the more severe case: its as-built activity is
\SI{\ankleSatBuilt}{\percent}, and the selected rating increases from
\SI{\ankleBuilt}{\Nm} to \SI{\ankleReq}{\Nm}. The \underGroupB{} exceeds the budget
more narrowly, at \SI{\kneeSatBuilt}{\percent}.

The fitted actuator mass decreases from \SI{\massBuilt}{\kilogram} to
\SI{\massRec}{\kilogram}. Pricing the same ratings with the lightest covering catalog
parts gives \SI{\catBuilt}{\kilogram} and \SI{\catRec}{\kilogram}. Both estimates decrease,
but the amounts differ substantially. We therefore emphasize the removed torque deficit,
rather than quantify mass savings.

\begin{table}[t]
\centering
\caption{Sizing rules applied to the as-built rollouts. Set masses use Eq.~\eqref{eq:mass}.
Measured peak torque cannot reveal demand above the installed clipping limit.}
\label{tab:baselines}
\footnotesize
\begin{tabular}{@{}lcc@{}}
\toprule
Sizing rule & \underGroup{} [\si{\Nm}] & Set mass [\si{\kilogram}] \\
\midrule
constraint activity & \ankleReq & \massRec \\
peak torque & \basePeakAnkle & \basePeakMass \\
peak $\times1.5$ & \basePeakFifAnkle & \basePeakFifMass \\
$\mathrm{RMS}/c$ & \baseRmsAnkle & \baseRmsMass \\
\bottomrule
\end{tabular}
\end{table}

The simple sizing rules disagree (Table~\ref{tab:baselines}).
Peak torque returns the as-built set. Peak torque multiplied by 1.5 selects the same
\underGroup{} rating as activity-based sizing, but gives a modeled set mass of
\SI{\basePeakFifMass}{\kilogram} rather than \SI{\massRec}{\kilogram}.
The difference lies in the allocation elsewhere, not the selected ankle rating.

We evaluate the assembled vector because changing several ratings can redistribute load.
The \underGroup{} activity decreases from \SI{\composeAnkleBuilt}{\percent} to
\SI{\composeAnkleComp}{\percent}, and every group remains within the pooled budget.
The closest group is \composeWorst{}, at \SI{\composeWorstComp}{\percent}.
This design needs no repair step; that outcome is not guaranteed in general.

The marginal vector uses \nSKUrec{} distinct ratings, compared with \skuN{} in the
as-built robot. We consolidate it to \skuN{} rating classes and evaluate the resulting
design. The selected ratings are \expandafter\SIlist\expandafter{\skuSet}{\Nm},
with \skuAssign. Every group meets the pooled budget on its sample mean.
The worst group is the \skuWorstGroup{}, at \SI{\skuWorst}{\percent},
compared with \SI{\skuBuiltWorst}{\percent} for the as-built set.

This result has two qualifications. First, selection uses means rather than confidence
bounds. The estimated \SI{95}{\percent} interval for the worst group's mean is
\SIrange{\skuWorstLo}{\skuWorstHi}{\percent} over \nDraws{} draws.
Individual pooled draws range from \SI{\skuWorstDrawLo}{\percent} to
\SI{\skuWorstDrawHi}{\percent}. Both cross the budget, so this is an empirical mean
pass, not a confidence-qualified requirement.

Second, pooling masks differences between tasks. The \skuTaskWorstGroup{} reaches
\SI{\skuTaskWorst}{\percent} activity on \skuTaskWorstTask{} alone despite satisfying
the pooled criterion. A specification for a different task mixture must use the corresponding
task weights. The knee requirement is driven by kneel-to-stand, whereas the \underGroup{}
is undersized on five of the six tasks.

Consolidation increases the catalog-priced actuator mass by \SI{\skuCatDelta}{\kilogram}
from \SI{\skuCatBuilt}{\kilogram}, without changing the number of rating classes.
These are simulated requirements, not a qualified parts order.
Section~\ref{sec:limits} states the additional supplier requirements.

\subsection*{Sensitivity to Evaluation Choices}
The selected rating depends on the activity budget. Across the tested budgets, the
\underGroup{} remains undersized, but its requirement ranges from
\SI{\budgetAnkleHiB}{\Nm} to \SI{\budgetAnkleLoB}{\Nm}. At
\SI{\budgetStrict}{\percent}, no tested knee rating meets the budget, so the grid contains
no complete specification. Reducing the sample to the first \deepThin{} of
\deepDraws{} draws preserves all \deepGroups{} selections in this dataset.
This is one subset comparison, not a guarantee for every sample of that size.

Moving the payload to the composite center of mass increases peak arm demand by
\comPeakX$\times$. The largest transient reaches \SI{\comWorstPeak}{\Nm} against the
specified \SI{\comSkuArm}{\Nm} arm rating. These rollouts use raised effort limits:
they measure demand sensitivity, not closed-loop adequacy at the specified rating,
and do not test the ankle requirement.

The paired mass comparison uses a \mcSteps-step horizon rather than the main $T=500$.
Carrying design-dependent actuator mass relaxes \mcLower{} of \mcTotal{} group
requirements and tightens \mcHigher{}; the \underGroup{} remains at
\SI{\mcAnkleC}{\Nm} in both arms. Mean body-position error is
\SI{\mcErrC}{\centi\metre} with coupling and \SI{\mcErrU}{\centi\metre} without it.
This supports comparable tracking over the shorter horizon. The relevant result is the
difference between the paired arms, not a replacement for the main sweep's ratings.

\subsection{Validation Against Retrained Policies}
\label{sec:rf}
The design oracle estimates demand without retraining for each candidate. We test that
estimate against specialists trained for individual ratings on the driving task for each
of \rfGroups{} groups. Oracle and specialists use matched warm starts and training budgets.
The specialists use fixed designs and their associated actuator masses.
We evaluate the ankle on the floor pick, the knee on kneel-to-stand, and shoulder roll
on the two-handed carry. Table~\ref{tab:fidelity} compares the selected ratings and
activity at those ratings. We compute the Pearson correlation $r$ between the two
$\log_{10}$ activity curves, with values floored at $10^{-5}$.

\begin{table}[t]
\centering
\caption{Rating selections and activity for the design oracle and per-design specialists.}
\label{tab:fidelity}
\small
\setlength{\tabcolsep}{2.5pt}
\begin{tabular}{@{}lrrrrr@{}}
\toprule
& \multicolumn{2}{c}{Rating [\si{\Nm}]} & \multicolumn{2}{c}{Activity [\%]} & \\
\cmidrule(lr){2-3}\cmidrule(lr){4-5}
Group & Oracle & Specialist & Oracle & Specialist & $r$ \\
\midrule
\underGroup{} & \rfReqOracle & \rfReqSpec & \rfOracleReq & \rfSpecReq & \rfCorr \\
\underGroupB{} & \multicolumn{2}{c}{Unresolved} &
  \rfKneeOracleHi & \rfKneeSpecHi & \rfKneeCorr \\
shoulder roll & \rfShldReqOracle & \rfShldReqSpec &
  \rfShldOracleLo & \rfShldSpecLo & \rfShldCorr \\
\bottomrule
\end{tabular}
\end{table}

The ankle and shoulder-roll selections agree. For the knee, the table reports activity
at \SI{\rfKneeHi}{\Nm}, the largest tested rating; neither arm meets the task-specific
budget there. This does not contradict the assembled design's pooled mean pass:
the two criteria average over different task sets.

These comparisons support the oracle within the tested set, not for every possible
controller strategy. A specialist could find a different behavior and therefore a
different demand profile.

\subsection{Control Performance}
\label{sec:h2h}
We next compare control performance on the as-built and specified simulated robots.
For \hhTasks{} tasks and \hhSeeds{} seeds, both policies start from the same checkpoint
and are fine-tuned for the same number of iterations. The arms differ only in effort
limits and design-dependent link masses. We compare mean return over the last
\hhPlateau{}\,\% of training.

The specified design leads in \hhWins{} of \hhN{} task--seed pairs
(sign test $p=\hhSignP$). Mean improvements are \hhLoco\,\% for locomotion,
\hhKneel\,\% for kneel-to-stand, and \hhLat\,\% for the single-arm floor pick.
Across-seed standard deviations are \hhLocoSd, \hhKneelSd{} and \hhLatSd{} percentage
points, respectively. Episode length improves in \hhEpWins{} of \hhEpN{} pairs
($p=\hhEpSignP$). These are small but consistent fine-tuning gains, largest where the
as-built activity is highest. They do not measure variability across independent
training runs.

\subsection{Parallel-Ankle Attribution}
\label{sec:ankle}
The parallel ankle uses two identical motors and rod linkages to drive passive pitch and
roll joints. With the linearized transmission ratios,
$\tau_{\text{pitch}}=2.3\,\tau_m$ and $\tau_{\text{roll}}=0.7\,\tau_m$.
Pitch is the motors' common mode, and roll is their differential mode; normalized axis
utilization is $|\tau_1\pm\tau_2|/(\hat\tau_1+\hat\tau_2)$.

Across the task suite, the as-built ankle's 99th-percentile utilization is
\SI{99}{\percent} in roll and \SI{74}{\percent} in pitch. The observed limitation is
therefore associated with the axis disadvantaged by the $3.3\times$ transmission ratio.
At the recommended \SI{\ankleReq}{\Nm} motor rating, the idealized axis capacities are
\SI{207}{\Nm} in pitch and \SI{63}{\Nm} in roll.

The separate quantiles do not describe simultaneous demand. For identical motor limits,
$(|\tau_1+\tau_2|+|\tau_1-\tau_2|)/(2\hat\tau)
=\max(|\tau_1|,|\tau_2|)/\hat\tau\le1$ at each instant.
The two axes share the same motor capacity, so a linkage rebalance trades one axis against
the other. Increasing motor rating raises both capacities. A peak-torque search can make
that increase without identifying the limiting axis; geometry synthesis can instead use
the axis-level demand profile~\cite{cervettini2025ankle}.

\section{Analysis: Action-Space Reachability}
\label{sec:reach}
Action parameterization determines how a rating change affects the commands available to
the policy. The action $\boldsymbol a=\pi(\boldsymbol o)\in[-1,1]^{N}$ sets targets
$\boldsymbol q^{\mathrm d}=\boldsymbol q^0+\boldsymbol\alpha\odot\boldsymbol a$.
The fixed-gain controller then commands
$u_i=K_p(q_i^{\mathrm d}-q_i)-K_d\dot q_i=b_i+K_p\alpha_i a_i$,
where $b_i=K_p(q_i^0-q_i)-K_d\dot q_i$ depends on the state.
At a fixed state, the action changes $u_i$ over an interval centered on $b_i$ with
half-width $K_p\alpha_i$. This is incremental action authority, not a bound on total torque.

Suppose the scale is built from the as-built rating and left unchanged:
$\alpha_i=\kappa\hat\tau^{\mathrm b}_{(i)}/K_p$, with $\kappa=0.25$.
The ratio $K_p\alpha_i/\hat\tau_{(i)}
=\kappa\hat\tau^{\mathrm b}_{(i)}/\hat\tau_{(i)}$ compares the command interval's
half-width with the clip's. It equals \SI{\goReach}{\percent} at the as-built design
and decreases for larger ratings. The command interval is centered on $b_i$, while the
clip is centered on zero. Thus the ratio compares widths, not distance to saturation:
tracking and damping can still cause clipping.

On the quadruped, raising the hip rating from \SI{\goBuiltHip}{\Nm} to
\SI{\goStrongHip}{\Nm} leaves the fixed-scale command interval unchanged.
Its half-width is then \SI{\goStrongUnreach}{\percent} of the larger rating.
We train one specialist per design over \goSeeds{} seeds and compare forward speed at
matched speed commands. With action scale tied to rating, the larger-actuator design is
\SI{\goGain}{\percent} faster; every seed improves (paired $t=\goT$).
With a fixed scale, the same designs show no consistent speed advantage
(differences of \SIlist{\goFrozenLo;\goFrozenHi}{\metre\per\second}).

We can compute the width ratio before searching from the gains, action scale, and candidate
rating. It is a useful diagnostic for the position-target policies discussed in
Sec.~\ref{sec:related}.

We also compare fixed and conditioned action scales on the humanoid. Both arms start from
one oracle and receive the same fine-tuning budget. We evaluate \abLevels{} ankle ratings
over five tasks, with \abDraws{} draws per level. Under fixed scaling, we detect no rank relationship ($\rho=\abFrozenRho$, $p=\abFrozenRhoP$).
Under conditioned scaling, return increases by \SI{\abScaleGain}{\percent} from
\SI{\abLo}{\Nm} to \SI{\abMid}{\Nm}
($|t|=\abScaleT$, $p\abScaleTP$); the fixed arm has no resolved difference over that
interval ($|t|=\abFrozenT$, $p=\abFrozenTP$).

The conditioned means across the five ratings are \abMeans. They decrease above
\SI{\abMid}{\Nm}; the upper-range test ($p=\abScaleFlatTP$) establishes neither a
plateau nor the observed \SI{\abScaleFlatDelta}{\percent} decline as a resolved effect.
Conditioning also increases ankle activity at the main specification's rating, from
\SI{\abSatFrozReq}{\percent} to \SI{\abSatCondReq}{\percent} in this comparison.
These separately fine-tuned five-task policies differ from the main six-task oracle.
Their demand levels therefore should not replace those in Table~\ref{tab:spec}.

\section{Scope and Limitations}
\label{sec:limits}
The experiments support actuator sizing for the evaluated policies, task mixture, and
activity budget. The assembled design meets that budget on empirical pooled means, and
the specialist and fine-tuning comparisons provide additional evidence for the resulting
requirements. These results remain simulation-based; physical actuator performance and
transfer to hardware have not been evaluated.

The requirements inherit the simulator's approximations. Actuator masses are estimated
from catalog data and incorporated into link mass and inertia without shifting link
centers of mass. The ankle analysis uses fixed transmission ratios. These choices support
a first-order design comparison, while the payload-placement study examines a separate
sensitivity to load position. Selecting physical components additionally requires
electrical, thermal, torque--speed and mechanical qualification.

The task mixture, activity budget and sweep resolution also affect the selected ratings.
Policies are conditioned to \SI{400}{\Nm}, but the sweep stops at \SI{250}{\Nm}.
The knee meets the pooled criterion there, with no intermediate rating between
\SIlist{200;250}{\Nm} tested, but remains above the task-specific budget in both the
oracle and specialist evaluations. This identifies an unresolved task-specific requirement
rather than invalidating the pooled result. Comparisons with peak and RMS rules establish
the benefit over those baselines; they do not establish superiority over all analytical
sizing methods.

\section{Conclusion}
Constraint activity complements task return with group-level evidence about torque-limit
utilization. In the evaluated humanoid task suite, it identifies \nUnder{} undersized
groups and \nOver{} groups with surplus, and attributes the ankle limitation specifically
to roll. Marginal sweeps and composed-design evaluation yield a \skuN-rating specification of
\expandafter\SIlist\expandafter{\skuSet}{\Nm}, with a catalog-priced mass increase of
\SI{\skuCatDelta}{\kilogram} over the as-built set. Specialist and fine-tuning comparisons
provide additional evidence for these policy-dependent requirements. Separate experiments
show that action parameterization also changes demand and performance.
The specification meets the pooled activity budget on empirical means; task-specific
adequacy, uncertainty, and hardware qualification remain separate considerations.
The database, measurements and launch scripts will be released with the camera-ready
version, with a manifest linking each result to its artifact and configuration.

\IEEEtriggeratref{23}
\bibliographystyle{IEEEtran}
\bibliography{refs}

\end{document}